\documentclass{article}

\usepackage[dblblindworkshop,final]{neurips_2026}
\workshoptitle{VLM4RWD}

\usepackage[utf8]{inputenc} 
\usepackage[T1]{fontenc}    
\usepackage{hyperref}\hypersetup{hidelinks}       
\usepackage{url}            
\usepackage{booktabs}       
\usepackage{amsfonts}       
\usepackage{amsmath}        
\usepackage{nicefrac}       
\usepackage{microtype}      
\usepackage{xcolor}         
\usepackage{graphicx}       

\title{SIQ2-Long: Evaluating Evidence Retrieval for Long-Horizon Social Reasoning}

\author{
  Tom Cohen \\
  MIT Media Lab \\
  \texttt{tomco@mit.edu} \\
  \And
  Sheer Karny \\
  MIT Media Lab \\
  \And
  Yasith Samaradivakara \\
  MIT Media Lab \\
}

\begin{document}

\maketitle

\begin{abstract}
Vision-language models (VLMs) have made significant progress in social reasoning capabilities, with open-source VLMs exceeding 70\% accuracy on the social intelligence benchmark Social-IQ 2.0 \citep{wilf2023siq2}. However, two limitations persist, hampering their reliable deployment outside of well-defined benchmarks.
First, VLMs struggle to reason over the time horizons of realistic social interactions and therefore require their surrounding systems to first localize evidence. 
Second, vision-language encoders are typically trained to align visually descriptive text with visual content, whereas social reasoning involves alignment between an observation and its cause (e.g., “Why is person X frustrated?”).
Together, these limitations suggest that current systems may not faithfully retrieve evidence within long-horizon social contexts.
In this work, we first establish the need for evidence retrieval in long-horizon contexts, evaluating five frontier VLMs on progressively longer video inputs. 
As we extend Social-IQ 2.0's clips from 1 minute to 5-10 minutes, QA accuracy of VLMs drops by up to 15.6 percentage points, with some models refusing longer inputs altogether.
We then present SIQ2-Long, an augmentation of the Social-IQ 2.0 benchmark into long form, testing both video QA and evidence retrieval.
We find that, given a multiple-choice question, video-language encoders struggle to localize the relevant one-minute ``oracle'' clip within a video, with top-1 performance ranging from 40\% to near chance. 
However, when asked to retrieve the same oracle from a pool of segments drawn from other videos, all encoders perform substantially better, pointing to a gap between high-level semantic matching and nuanced evidence localization.
Training a residual adapter to align queries with their corresponding oracle clips improves retrieval accuracy by up to 21.7 percentage points. However, further analysis suggests that what is learned may be more structural than inferential --- which clips tend (or tend not) to be evidence, rather than which clip answers the question. Despite large gains in retrieval accuracy, downstream QA improves only modestly, suggesting that many of the newly retrieved oracle segments come from videos where neighboring, non-oracle context is already sufficient to answer the question. Query analyses further show that incorporating the answer options substantially improves retrieval across encoders compared with using the question, or even the answer, alone. Together, our results expose two persistent bottlenecks in long-horizon social reasoning: localizing evidence within semantically similar temporal context, and reliably reasoning over that evidence once found. Code and dataset construction scripts are publicly available.\footnote{\url{https://github.com/tomcohen13/siq2long}}
\end{abstract}

\break

\section{Introduction}
Real-world social interactions both unfold over long horizons and require inference over partially observable targets such as a subject's mental state. Frontier models have shown increasing capability at explicit retrieval from long-horizon video content, but their performance is unknown in situations where grounding must be inferred, such as what we find in social reasoning.

Current social reasoning benchmarks focus on short-horizon content, making it difficult to evaluate VLMs readiness for deployment in realistic social settings.  
Social-IQ 2.0, for example, pairs each question with a 60-second video it was directly written about. Perhaps unsurprisingly, models perform well: Gemini 2.5 Pro answers 74.1\% correctly from \textit{video alone} (Table 2). But that protocol hands the model its evidence, analogous to handing a book that is open on the page where the answer resides. It measures whether a system can interpret the content it is shown; it does not measure whether the system would have found that page in the first place. We take this to be a substantive omission rather than a convenience. Social intelligence involves recognizing which prior experiences bear on the present situation, drawing upon accumulated memory in addition to present-moment context. A system that cannot identify which prior evidence is relevant remains incomplete as a model of social intelligence.

Across five frontier VLMs, QA accuracy on Social-IQ 2.0 declined steadily as video clips grew from one minute to 5–10 minutes, with Gemini 2.5 Flash dropping 15.6 percentage points and two of the five models failing to process the longer inputs altogether (Table 2). Therefore, even when long-form video \textit{can} be processed directly, attending to the full interaction is increasingly costly and inefficient as temporal context grows. Retrieval offers a way to decouple reasoning cost from the total duration of accumulated context, restricting expensive VLM inference to the subset of evidence likely to matter. For social systems that are expected to reason over hours of interaction history, some form of evidence selection becomes difficult to avoid.

Yet locating relevant social evidence is structurally not equivalent to conventional visual retrieval. Vision-language encoders are typically optimized for alignment between descriptive text and visual content. For example, a positive pair could be the text “a dog running in the park” and a corresponding visual scene. Social reasoning often requires a different, more inferential kind of alignment: resolving an observed interaction with an underlying cause, emotion, intention, or relationship. Take, for example, the question: “How does the woman in black feel about the woman in the dress?” Unlike a descriptive query, the question itself does not specify what the relevant evidence should depict: the answer could correspond to many semantically distinct states, each of which may itself have many different visual manifestations. The relevant clip is therefore not necessarily the one most semantically similar to the question, but the one that provides the evidence needed to resolve it. This raises a basic question: can representations learned for descriptive alignment reliably retrieve evidence for inferential social reasoning?

Social-IQ 2.0 already contains the ingredients needed to test this question: a long source video-plus-transcript, a question tied to a particular window within it, and a record of where that window occurs. What the benchmark does not require is finding that window. Social-IQ 2.0 is a multiple-choice benchmark for social reasoning. Each item presents a 60-second clip of a social interaction, together with its transcript, a question, and four candidate answers. For every clip, the dataset also records where that 60-second window occurs in the original, longer video. This lets us recover the exact clip the question was written about and use it as the oracle around which \textbf{SIQ2-Long} is constructed.
We recover the original source videos and partition each into one-minute chunks around the Social-IQ 2.0 window, preserving that window exactly as one candidate chunk. This original clip serves as the oracle: the evidence for answering the question, now placed among neighboring one-minute chunks for the retriever to distinguish. Nothing about the question-answering task changes: the wording, answer choices, and correct answer remain identical to Social-IQ 2.0. A model answering from the oracle chunk is therefore solving the original benchmark task exactly as intended. This gives us a natural reference point for measuring what is lost when the model must first retrieve its own evidence. Furthermore, each retrieval candidate includes both video and aligned subtitle text, allowing us to evaluate visual, textual, and multimodal retrieval.
The resulting benchmark contains 748 source videos, totaling 5,630 candidate chunks, with a median duration of 5.9 minutes per video and six chunks per retrieval pool. We exclude cases that collapse to a trivial single-candidate task, as well as a small number of unusually long videos that would create qualitatively different retrieval regimes.

Using SIQ2-Long, we evaluate frozen encoders and trained retrieval heads and find three consistent patterns:

\textbf{Frozen encoders identify the video, not the minute.} When ranking chunks within the correct video, X-CLIP recovers the oracle at 19.3\%, below the 22.4\% chance baseline. Yet when the same question is matched against an equally sized pool of chunks from other videos, accuracy rises to 36.2\%. This gap suggests that the encoder captures coarse video-level relevance but struggles to distinguish among segments from the same video, where visual information is shared.

\textbf{Question-only retrieval can rank uninformative chunks above the evidence.} Across X-CLIP and Perception Encoder, near-silent or truncated chunks are often ranked ahead of the oracle when the query contains only the question. Supplying the candidate answers, which are declarative and therefore more descriptively aligned with the visual content, reverses this ordering for X-CLIP and narrows it for PE-Video. This pattern is consistent with our hypothesis that interrogative social queries provide a weak descriptive target for similarity-based retrieval.

\textbf{A trained retrieval head improves ranking largely independently of the question.} Training a lightweight head over frozen embeddings raises top-1 oracle retrieval by 21.7 percentage points and pushes uninformative chunks down the ranking. Yet replacing each query with an unrelated question keeps most of this gain: the adapted retriever given the wrong question still ranks the oracle above where the frozen encoder ranks it with the correct one. In other words, much of what the head learns appears to be structural -- which chunks tend to contain evidence and which do not -- rather than question-specific alignment. Despite these gains, downstream QA barely moves. Oracle inputs improves accuracy over a random within-video chunk by only 0.6–7.7 points, while frozen and adapted top-1 retrieval perform similarly to random, suggesting that nearby non-oracle context often contains enough information to support the answer.

Taken together, these results help localize where long-horizon social reasoning systems fail: both in finding the right evidence and in making effective use of it once found.

\begin{figure}[htbp]
    \centering
    \includegraphics[width=\linewidth]{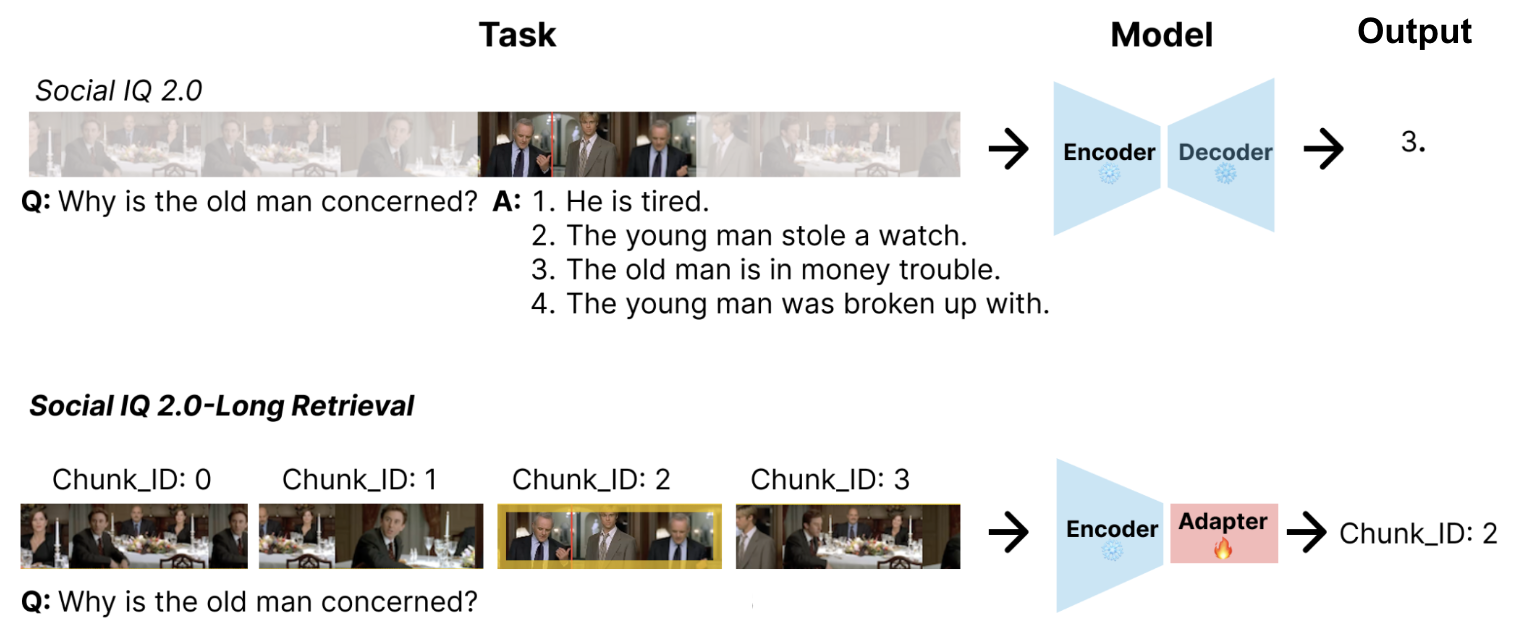}
    \caption{\textbf{Task differences between Social-IQ 2.0 (SIQ2) and SIQ2-Long.} In SIQ2, the model receives a short, evidence-containing clip and selects the correct answer from four candidates. In SIQ2-Long, the model must first locate the relevant evidence within the full-length video, partitioned into one-minute chunks. The retrieval task, illustrated here in the question-only setting, measures whether the model correctly identifies the original clip (the oracle), highlighted in yellow.}
    \label{fig:task-description}
\end{figure}

\section{Related Work}

\paragraph{Multimodal Benchmarks for Social Reasoning in Video.}
Recent progress in artificial social intelligence has been driven by multimodal benchmarks that frame social reasoning as video-grounded question answering. Social-IQ 2.0 evaluates multimodal social understanding over socially rich clips requiring visual, auditory, and textual integration \citep{wilf2023siq2}. SIV-Bench decomposes social reasoning into scene understanding, state reasoning, and dynamics prediction, highlighting persistent weaknesses in relational and dynamic inference \citep{kong2025sivbench}. TVQA similarly demonstrates the importance of temporal and dialogue grounding in video QA \citep{lei2018tvqa}, while affect-oriented datasets such as MELD and models such as MMTC-ESC emphasize the role of emotional and cross-modal cues in social interpretation \citep{poria2019meld,xie2023mmtcesc}. These benchmarks advance multimodal social perception, but they remain episodic: the relevant clip is provided at inference time, leaving evidence selection outside the task.

\paragraph{Long-Horizon Video Understanding and Retrieval.}
Long-form video benchmarks such as Ego4D \citep{grauman2022ego4d}, EgoSchema \citep{mangalam2023egoschema}, Ego-Exo4D \citep{grauman2024egoexo4d}, and LongVideoBench \citep{wu2024longvideobench} probe memory, long-range temporal structure, and reasoning over extended visual context. A related line of work addresses temporal grounding directly. ReVisionLLM \citep{hannan2025revisionllm}, for example, recursively localizes events in hour-long videos from language queries. Our setting differs in a key respect: temporal-grounding queries typically describe the event to be located, whereas social questions often specify only the relation or inference to resolve. The target evidence may therefore be limited in its descriptive alignment with the query itself. Retrieve-then-reason systems such as VideoRAG \citep{jeong2025videorag,ren2025videorag} and VRAG \citep{gia2025vrag} have shown promise, selecting relevant video segments before LLM-based answering. However, they are mainly evaluated by downstream QA accuracy and on descriptive queries. Across these settings, a common evaluation pattern remains: models are usually asked either to reason over a bounded clip or to localize a descriptively specified event. SIQ2-Long scores retrieval against human-labeled oracles and tests QA on inferential social questions, allowing better visibility into the potential failure points in the system.

\section{SIQ2-Long}

\paragraph{Construction.}
SIQ2-Long extends Social-IQ 2.0 from short-form question-answering to long-horizon evidence retrieval. Social-IQ 2.0 provides 60-second clips with transcripts, each of which is paired with one or more multiple-choice questions. Importantly, the dataset records absolute positions of the clips within the source videos they were cut from. We recover these source videos and partition them into one-minute chunks around the original Social-IQ 2.0 clip, preserving that clip window as-is. This original clip serves as the \emph{oracle}: the evidence for answering the question, now placed among neighboring one-minute chunks for the retriever to distinguish. Short residual slivers at the ends of videos are absorbed into neighboring chunks (but never into an oracle chunk) if under 10 seconds, or retained as standalone chunks if longer.

The original QA supervision of Social-IQ 2.0 is preserved exactly: each question keeps its original wording, candidate answers, and label. Answering from the oracle chunks therefore reproduces the original Social-IQ 2.0 setting, giving us a clean reference condition for evaluating retrieval. Each candidate chunk is defined by a temporal window over the source video and contains two aligned modalities: the video segment itself and all subtitle lines (text-only) whose timestamps fall within that window. This construction allows us to evaluate retrieval from visual features alone, subtitle text alone, or a fused multi-modal representation, and to separate failures of visual matching from failures that persist even when linguistic information is available.

\paragraph{Dataset statistics and splits.}
The resulting benchmark contains 748 source videos and 5,630 candidate chunks, with a median video duration of 5.9 minutes and six chunks per retrieval pool. Videos yielding fewer than two chunks are removed because retrieval would be trivial, while a small number yielding more than twenty chunks are excluded to avoid qualitatively different retrieval regimes. In total, 72 videos are removed by these filtering criteria. Splits are defined at the video level, ensuring that all chunks from a held-out video remain held out, including when serving as negatives during training. An additional 122 recovered videos contain no labeled questions but are still used as non-oracle retrieval candidates. All model and hyperparameter choices are made on the development split; the test split is evaluated once.
\begin{table}[t]
\centering
\begin{tabular}{lrrrl}
\toprule
Split & Videos & Chunks & Questions & Source split \\
\midrule
Train & 406 & 2,953 & 2,876 & SIQ2 train \\
Dev & 101 & 732 & 718 & SIQ2 train \\
Test & 119 & 776 & 778 & SIQ2 validation \\
\bottomrule
\end{tabular}
\caption{SIQ2-Long dataset splits.}
\end{table}

\paragraph{Reproducibility and limitations.}
Social-IQ 2.0 references approximately 1,500 source videos, of which 748 remained retrievable at the time of our reconstruction. Because the benchmark distributes YouTube identifiers rather than archived media, source availability has decayed over time. SIQ2-Long therefore reflects the subset that could still be recovered, and we release the reconstruction metadata and embedding caches to improve reproducibility despite this dependency.

\section{Experiments}

Our experiments separate two sources of failure in long-horizon social reasoning: whether models can reason effectively as temporal context grows, and whether retrievers can identify the evidence that matters within that context.

\subsection{Long-Context Performance Degradation}

To quantify how increasing input context directly affects social reasoning performance, we evaluate frontier VLMs on progressively longer versions of the original Social-IQ 2.0 examples. For each question, we recover the source video containing the original 60-second Social-IQ 2.0 clip and expand the context around that window to construct longer inputs while keeping the original evidence in it.

We evaluate three input-size buckets: the original 1-minute clip, an expanded 1-5 minute context, and a 5-10 minute context. Each resulting clip is passed directly to the model without retrieval or architectural augmentation, and accuracy is measured on the original Social-IQ 2.0 multiple-choice question. This isolates the effect of additional temporal context while holding the underlying QA task fixed. We evaluate five frontier VLMs in their native video-input setting. Results are reported in Table~\ref{tab:long_video_scaling}.

\begin{table}[t]
\centering
\caption{Zero-shot Social-IQ 2.0 accuracy as video context increases. ``--'' indicates that the model could not process the longer input.}
\label{tab:long_video_scaling}
\begin{tabular}{lccc}
\toprule
\textbf{Model} & \textbf{1 min} & \textbf{1--5 min} & \textbf{5--10 min} \\
\midrule
Gemini 2.5 Pro   & 74.14 & 70.13 & 68.83 \\
Gemini 2.5 Flash & 74.11 & 61.21 & 58.55 \\
Xiaomi MiMo V2.5 & 57.09 & 53.60 & 49.10 \\
Gemma 4 31B      & 66.83 & 63.65 & -- \\
Qwen3-VL 32B     & 62.80 & 59.36 & -- \\
\bottomrule
\end{tabular}
\end{table}

\subsection{Zero-Shot Evidence Retrieval}

We ask whether pretrained video-language encoders can retrieve the oracle without task-specific training. For each question, we form the candidate pool as all chunks from its source video, including the Social-IQ 2.0 oracle. We encode each chunk independently and represent the query either as the question alone or concatenated with its four answer options. Chunks are ranked by cosine similarity to the query, and we report top-1 oracle retrieval accuracy. Because pool size varies with video length, chance is computed per question as $1/N$, yielding a 22.4\% baseline. We evaluate two frozen encoder families, X-CLIP and Perception Encoder (PE), using video, transcript, or fused representations, where fusion sums the modality embeddings and L2-normalizes the result.

Results (Table~\ref{tab:zero_shot_retrieval}) are strikingly consistent across both encoders. Question-only video retrieval is effectively at chance, while transcript and fused retrieval can fall below it. However, adding answer options helps substantially, particularly for X-CLIP, whose fused representation reaches 34.2\%. PE does not improve on X-CLIP despite being larger, newer, and equipped with an 8,192-token text encoder that reads the full transcript, suggesting that text context length is not the bottleneck. Simply scaling the pretrained representation therefore does not resolve within-video evidence retrieval. We next test whether the failure is general question--video matching or specifically distinguishing moments within the same interaction.

\begin{table}[t]
\centering
\caption{Within-video top-1 oracle retrieval accuracy (\%). Random selection achieves 22.4\%; the best constant positional baseline achieves 31.7\%.}
\label{tab:zero_shot_retrieval}
\begin{tabular}{llrr}
\toprule
\textbf{Representation} & \textbf{Query} & \textbf{X-CLIP} & \textbf{PE} \\
\midrule
Video      & Question          & 23.3 & 24.2 \\
Video      & + Options         & 26.3 & 26.0 \\
Transcript & Question          & 15.9 & 11.4 \\
Transcript & + Options         & 28.9 & 22.0 \\
Fused      & Question          & 19.7 & 12.0 \\
Fused      & + Options         & \textbf{34.2} & 25.1 \\
\bottomrule
\end{tabular}
\end{table}

\subsection{Where Retrieval Fails}

\begin{figure}[htbp]
    \centering
    \includegraphics[scale=0.75]{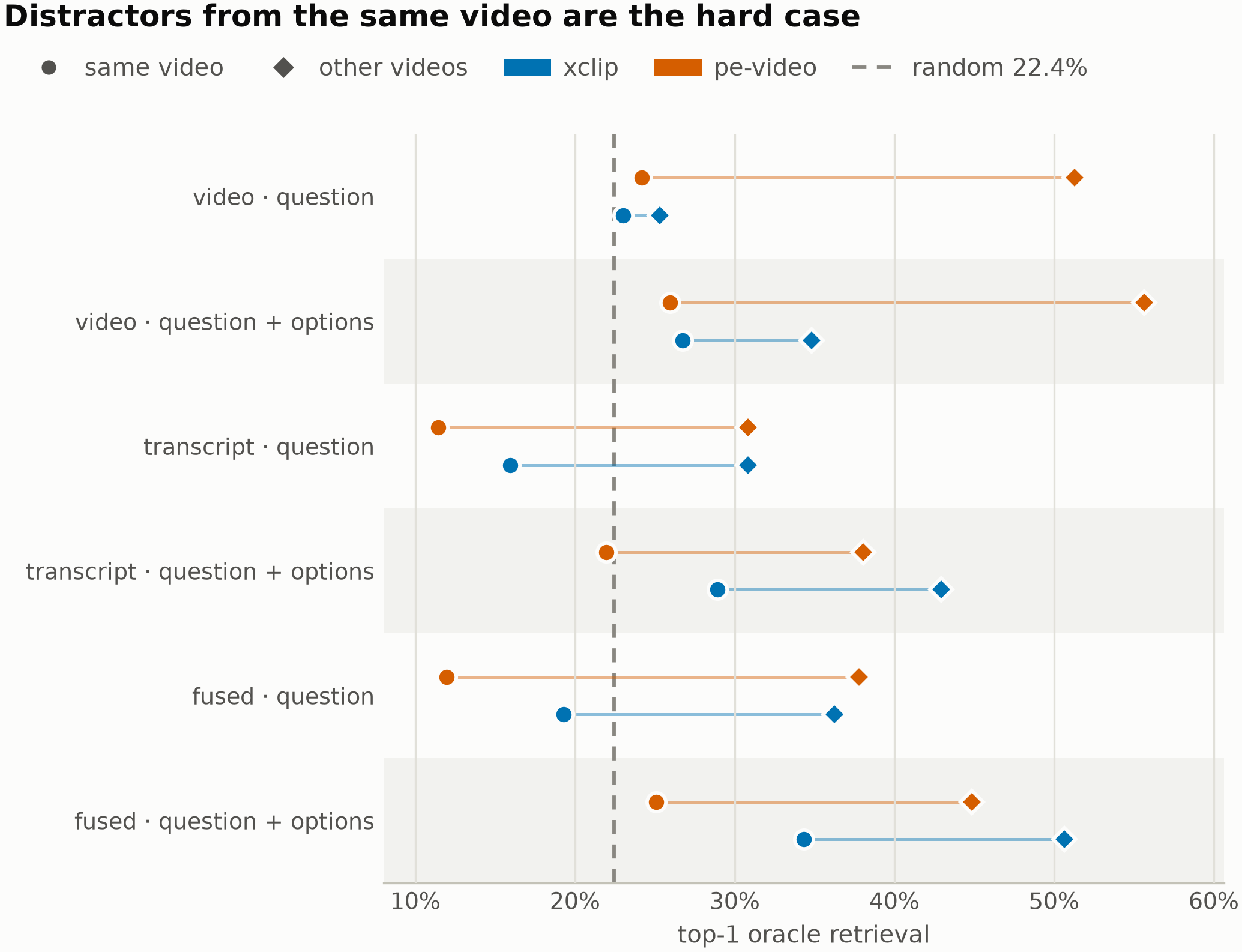}
    \caption{Cross-video distractors substantially improve retrieval across nearly all configurations, with the largest gap for PE video embeddings.}
    \label{fig:pool-contrast}
\end{figure}

Zero-shot retrieval is weak within a video, but this alone does not tell us whether the encoders fail to match questions to visual content in general or specifically fail to distinguish among moments from the same interaction. We therefore construct a matched cross-video control, replacing same-video distractors with an equal number of chunks sampled from other videos while preserving candidate-pool size. Figure~\ref{fig:pool-contrast} compares retrieval under the two settings. We evaluate the same frozen X-CLIP and PE representations under both within-video and cross-video retrieval. The contrast is especially pronounced for PE: using the video embedding and question alone, top-1 accuracy rises from 24.2\% within-video to 51.3\% cross-video. With answer options included, it rises from 26.0\% to 55.7\%. 

X-CLIP shows a smaller effect in its video tower, but larger gains in transcript and fused representations. These results suggest that the dominant failure is not coarse video identification, but fine-grained discrimination within the same interaction. This makes intuitive sense, as different minutes from one source video often share the same people, setting, and topic, making them descriptively similar even when they differ in the social evidence they contain. Consistent with this, within-video chunk embeddings are indeed found to be highly similar: mean chunk-to-chunk cosine reaches 0.904 for PE video embeddings and 0.737 for X-CLIP. The same encoders that separate descriptively different videos struggle when relevance depends on a more inferential distinction among visually similar moments.

Mean within-video chunk similarity is high for both encoders (0.904 for PE; 0.737 for X-CLIP), consistent with the idea that neighboring chunks collapse toward a shared video-level representation rather than remaining separable for fine-grained evidence retrieval.

\subsection{Learning to Retrieve}

We next ask whether task-specific training can recover the missing retrieval signal. Keeping the backbone frozen, we train a residual retrieval head (13.64M parameters) comprising separate MLPs for query and chunk embeddings, each with two hidden layers of 2,048 units and GELU activations.

For each question, we construct a query $q_i$ comprising the question and all candidate answers, and a candidate pool $\mathcal{C}_i$ comprising the oracle chunk $v_i^+$, all non-oracle chunks from the same video (hard negatives), and 1,024 chunks sampled from other videos (easy negatives), resampled at each epoch. We optimize the InfoNCE objective \citep{oord2018representation}:

\begin{equation}
\mathcal{L}_i = -\log \frac{\exp(s(q_i,v_i^+)/\tau)}{\sum_{v \in \mathcal{C}_i} \exp(s(q_i,v)/\tau)},
\end{equation}

where $s(\cdot,\cdot)$ denotes cosine similarity and $\tau$ is a learnable temperature parameter initialized at $0.07$. Training requires no supervision regarding which candidate answer is correct.

\begin{figure}[htbp]
    \centering
    \includegraphics[scale=0.8]{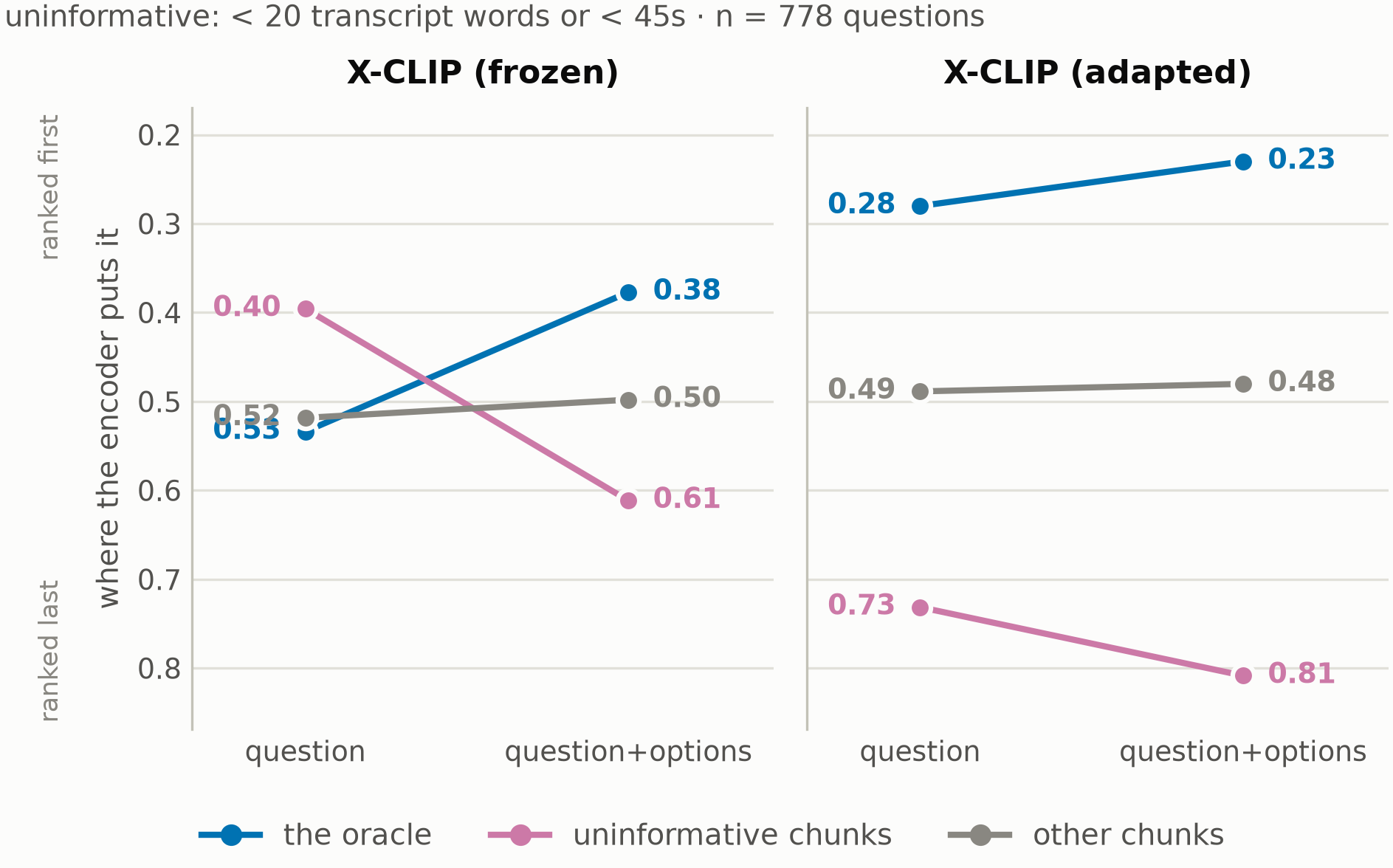}
    \caption{Changes in chunk rankings by X-CLIP, before and after training the retrieval head (adapter). Uninformative chunks are dropped to the bottom of the ranking whereas the oracle is promoted. Other chunks remain intact.}
    \label{fig:chunk-ordering}
\end{figure}

\subsection{Does Better Retrieval Improve QA?}

Finally, we ask whether improvements in oracle retrieval translate into better downstream reasoning. For each question, we provide the answering VLM with a single 60-second chunk selected under four conditions: a random within-video chunk, the top-1 prediction of frozen X-CLIP, the top-1 prediction of X-CLIP with the trained adapter, or the oracle. We evaluate four decoder-only VLMs on the original multiple-choice task.

\begin{figure}[htbp]
    \centering
    \includegraphics[scale=0.5]{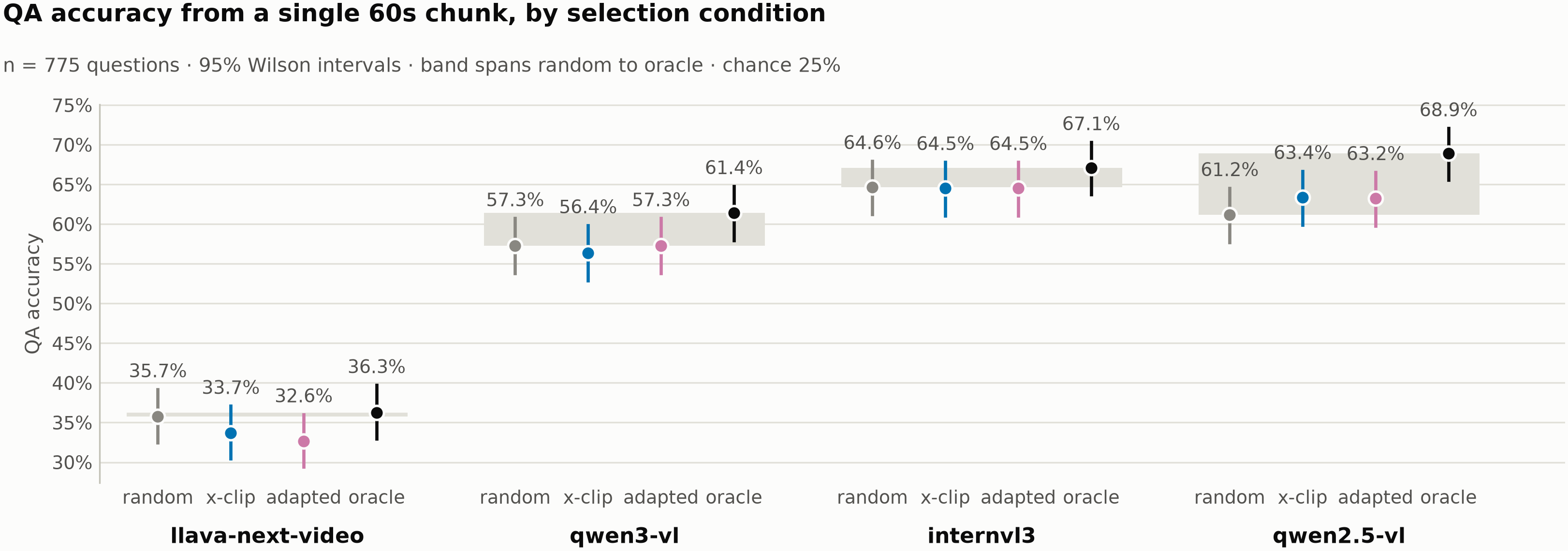}
    \caption{QA accuracy from a single 60-second chunk under random, frozen X-CLIP, adapted, and oracle selection. Gray bands show the headroom between random and oracle context. Oracle evidence helps, but learned retrieval does not consistently outperform random selection across answerers.}
    \label{fig:e2e-qa}
\end{figure}

Oracle evidence provides measurable but model-dependent headroom, improving over random selection by 0.6-7.7 percentage points. Yet neither frozen nor adapted retrieval produces a statistically significant improvement over random for any answerer. Even for Qwen2.5-VL, where oracle context yields the largest gain (+7.7 points), the adapted retrieval captures only 2.0 points of that headroom. Figure~\ref{fig:e2e-qa} summarizes the result. Thus, better retrieval accuracy does not necessarily produce more useful context for the answering model: the oracle matters, but current retrievers fail to capture much of its downstream value.

\section{Discussion and Limitations}

Our results suggest that long-horizon social reasoning fails in two places at once. Feeding VLMs progressively longer context degrades performance and quickly becomes inefficient, so some form of evidence localization seems inevitable. However, it is not the whole problem: even with oracle context, substantial QA performance gaps remain. In other words, these systems need to improve at both retrieving evidence and reasoning over it. The retrieval side also appears poorly matched to the task itself. For example, encoders are better at identifying which video is relevant to the query when the ``distractors'' come from other videos but struggle to separate scenes from the same video, which is exactly what we need them to do in real-world deployment.

SIQ2-Long also makes clear that exact oracle retrieval is not the same thing as useful retrieval. The oracle is the minute-long clip the question was written about, but it is \textit{not necessarily the only minute from which the question can be answered}. In other words, given the nature of social interactions, there could be more than one oracle. That helps explain why a random within-video chunk can perform surprisingly close to learned retrieval, although oracle context still yields a small advantage. The benchmark also inherits several artifacts from Social-IQ 2.0: oracle positions are not uniform, oracle chunks tend to be linguistically richer than their neighbors, and many original YouTube sources are no longer recoverable. We therefore treat top-1 oracle accuracy as one diagnostic of retrieval quality, not a complete measure of downstream usefulness. Considering that multiple video segments could plausibly contain answers for the retrieval task, future work can explore top-k accuracy as a function of video length. Additionally, SIQ2-Long has a median video duration of 5.9 minutes, far shorter than what we would expect from real human interactions. Even so, within-video retrieval remains far from solved at this scale (at best 34.2\% top-1 against a 22.4\% chance baseline), positioning SIQ2-Long as a well-scoped benchmark for hill-climbing before tackling longer horizons.

The broader implication is that long-horizon social retrieval should not be treated as ordinary semantic matching over a larger search space. A useful retriever must identify the context that resolves the question, not merely the clip that looks most similar to it. Future work should therefore move toward retrieval objectives trained for inferential relevance, and toward benchmarks that permit multiple valid evidence spans or evaluate retrieved context by how much it actually helps the answerer. Bridging that gap between finding and reasoning is likely to matter more as social AI systems move from minute-long clips to interaction histories measured in hours.

\newpage

\bibliographystyle{plainnat}
\bibliography{refs}

@misc{wilf2023siq2,
  author       = {Alex Wilf and Leena Mathur and Sheryl Mathew and Claire Ko and Youssouf Kebe and Paul Pu Liang and Louis-Philippe Morency},
  title        = {Social-IQ 2.0 Challenge: Benchmarking Multimodal Social Understanding},
  year         = {2023},
  howpublished = {GitHub repository},
  url          = {https://github.com/abwilf/Social-IQ-2.0-Challenge}
}

@article{oord2018representation,
  title={Representation Learning with Contrastive Predictive Coding},
  author={van den Oord, Aaron and Li, Yazhe and Vinyals, Oriol},
  journal={arXiv preprint arXiv:1807.03748},
  year={2018}
}

@misc{kong2025sivbench,
  author        = {Fanqi Kong and Weiqin Zu and Xinyu Chen and Yaodong Yang and Song-Chun Zhu and Xue Feng},
  title         = {SIV-Bench: A Video Benchmark for Social Interaction Understanding and Reasoning},
  year          = {2025},
  eprint        = {2506.05425},
  archivePrefix = {arXiv},
  primaryClass  = {cs.CV},
  doi           = {10.48550/arXiv.2506.05425},
  url           = {https://arxiv.org/abs/2506.05425}
}

@inproceedings{lei2018tvqa,
  author    = {Jie Lei and Licheng Yu and Mohit Bansal and Tamara L. Berg},
  title     = {{TVQA}: Localized, Compositional Video Question Answering},
  booktitle = {Proceedings of the 2018 Conference on Empirical Methods in Natural Language Processing},
  year      = {2018},
  pages     = {1369--1379},
  publisher = {Association for Computational Linguistics},
  doi       = {10.18653/v1/D18-1167},
  url       = {https://aclanthology.org/D18-1167/}
}

@inproceedings{poria2019meld,
  author    = {Soujanya Poria and Devamanyu Hazarika and Navonil Majumder and Gautam Naik and Erik Cambria and Rada Mihalcea},
  title     = {{MELD}: A Multimodal Multi-Party Dataset for Emotion Recognition in Conversations},
  booktitle = {Proceedings of the 57th Annual Meeting of the Association for Computational Linguistics},
  year      = {2019},
  pages     = {527--536},
  publisher = {Association for Computational Linguistics},
  doi       = {10.18653/v1/P19-1050},
  url       = {https://aclanthology.org/P19-1050/}
}

@inproceedings{grauman2022ego4d,
  author    = {Kristen Grauman and Andrew Westbury and Eugene Byrne and others},
  title     = {{Ego4D}: Around the World in 3{,}000 Hours of Egocentric Video},
  booktitle = {Proceedings of the IEEE/CVF Conference on Computer Vision and Pattern Recognition (CVPR)},
  year      = {2022},
  pages     = {18973--18990},
  doi       = {10.1109/CVPR52688.2022.01842},
  url       = {https://openaccess.thecvf.com/content/CVPR2022/html/Grauman_Ego4D_Around_the_World_in_3000_Hours_of_Egocentric_Video_CVPR_2022_paper.html},
  eprint    = {2110.07058},
  archivePrefix = {arXiv},
  primaryClass  = {cs.CV}
}

@inproceedings{mangalam2023egoschema,
  author    = {Karttikeya Mangalam and Raiymbek Akshulakov and Jitendra Malik},
  title     = {{EgoSchema}: A Diagnostic Benchmark for Very Long-form Video Language Understanding},
  booktitle = {Advances in Neural Information Processing Systems (NeurIPS), Datasets and Benchmarks Track},
  year      = {2023},
  eprint    = {2308.09126},
  archivePrefix = {arXiv},
  primaryClass  = {cs.CV},
  doi       = {10.48550/arXiv.2308.09126},
  url       = {https://arxiv.org/abs/2308.09126}
}

@inproceedings{grauman2024egoexo4d,
  author    = {Kristen Grauman and Andrew Westbury and Lorenzo Torresani and others},
  title     = {{Ego-Exo4D}: Understanding Skilled Human Activity from First- and Third-Person Perspectives},
  booktitle = {Proceedings of the IEEE/CVF Conference on Computer Vision and Pattern Recognition (CVPR)},
  year      = {2024},
  doi       = {10.1109/CVPR52733.2024.01834},
  url       = {https://openaccess.thecvf.com/content/CVPR2024/html/Grauman_Ego-Exo4D_Understanding_Skilled_Human_Activity_from_First-_and_Third-Person_Perspectives_CVPR_2024_paper.html},
  eprint    = {2311.18259},
  archivePrefix = {arXiv},
  primaryClass  = {cs.CV}
}

@inproceedings{xie2023mmtcesc,
  author    = {Baijun Xie and Chung Hyuk Park},
  title     = {Multi-Modal Correlated Network with Emotional Reasoning Knowledge for Social Intelligence Question-Answering},
  booktitle = {Proceedings of the IEEE/CVF International Conference on Computer Vision (ICCV) Workshops},
  year      = {2023},
  url       = {https://openaccess.thecvf.com/content/ICCV2023W/ASI/html/Xie_Multi-Modal_Correlated_Network_with_Emotional_Reasoning_Knowledge_for_Social_Intelligence_ICCVW_2023_paper.html}
}

@article{wu2024longvideobench,
  title={Longvideobench: A benchmark for long-context interleaved video-language understanding},
  author={Wu, Haoning and Li, Dongxu and Chen, Bei and Li, Junnan},
  journal={Advances in Neural Information Processing Systems},
  volume={37},
  pages={28828--28857},
  year={2024}
}

@inproceedings{hannan2025revisionllm, title={ReVisionLLM: Recursive Vision-Language Model for Temporal Grounding in Hour-Long Videos}, author={Hannan, Tanveer and Islam, Md Mohaiminul and Gu, Jindong and Seidl, Thomas and Bertasius, Gedas}, booktitle={Proceedings of the IEEE/CVF Conference on Computer Vision and Pattern Recognition (CVPR)}, year={2025} }

@inproceedings{jeong2025videorag,
  title={VideoRAG: Retrieval-Augmented Generation over Video Corpus},
  author={Jeong, Soyeong and Kim, Kangsan and Baek, Jinheon and Hwang, Sung Ju},
  booktitle={Findings of the Association for Computational Linguistics: ACL 2025},
  pages={21278--21298}, year={2025}}

@article{ren2025videorag,
  title={VideoRAG: Retrieval-Augmented Generation with Extreme Long-Context Videos},
  author={Ren, Xubin and Xu, Lingrui and Xia, Long and Wang, Shuaiqiang and Yin, Dawei and Huang, Chao},
  journal={arXiv preprint arXiv:2502.01549}, year={2025}}

@inproceedings{gia2025vrag,
  title={VRAG: Retrieval-Augmented Video Question Answering for Long-Form Videos},
  author={Gia, Bao Tran and Le, Khiem and Do, Tien and Mai, Tien-Dung and Ngo, Thanh Duc and Le, Duy-Dinh and Satoh, Shin'ichi},
  booktitle={Proceedings of the IEEE/CVF Conference on Computer Vision and Pattern Recognition (CVPR) Workshops},
  year={2025}}

\end{document}